\pdfoutput=1
\documentclass[twocolumn,letterpaper]{IEEEAerospaceCLS}
\usepackage[T1]{fontenc} %
\usepackage{cite}

\usepackage{amsmath,amssymb,amsfonts}
\usepackage{dsfont} %
\usepackage{algorithmic}
\usepackage{graphicx}
\usepackage{textcomp}
\usepackage{float}
\usepackage{booktabs}
\usepackage{url}
\usepackage{multirow}
\usepackage{array}
\usepackage{tabularx}
\usepackage{bm}

\newcommand{\tablestyle}{\small\setlength{\tabcolsep}{4pt}\renewcommand{\arraystretch}{1.2}}

\def\BibTeX{{\rm B\kern-.05em{\sc i\kern-.025em b}\kern-.08em
    T\kern-.1667em\lower.7ex\hbox{E}\kern-.125emX}}

\begin{document}

\title{Safe Multi-Agent Spacecraft Docking with Control \\
Barrier Functions and Reinforcement Learning}

\author{%
Selim Olgu Pilav\\
Independent Researcher\\
United Kingdom\\
sop24@cantab.ac.uk
\thanks{\footnotesize This work has been submitted to the IEEE for possible publication. Copyright may be transferred without notice, after which this version may no longer be accessible.}
}

\maketitle

\thispagestyle{plain}
\pagestyle{plain}

\begin{abstract}
Autonomous multi-spacecraft docking is an increasingly important capability with the advent of on-orbit servicing and manufacture as well as distributed spacecraft operations. Proximity operations are safety-critical control problems that become more difficult as the number of spacecraft involved increases. Multiple chaser spacecraft must dock individually at assigned ports while maintaining collision-free trajectories under realistic inter-agent communication constraints. Multi-agent reinforcement learning (MARL) with centralised training and decentralised execution (CTDE) can synthesise decentralised policies feasible for on-board execution. However, MARL optimises expected return and does not provide hard safety guarantees against catastrophic events, such as collisions. We investigate whether control barrier functions (CBFs) can be used with communication-constrained MARL during training and deployment to enforce safety while preserving the performance of the learned policies.
A six-degree-of-freedom (6-DOF) multi-agent docking environment is developed using the Clohessy--Wiltshire relative-orbit dynamics equations and quaternion attitude kinematics. A proof-of-concept formulation is considered, where nine 6U CubeSat-sized chasers must simultaneously dock at a planar-faced target whose docking ports are spaced 1.1\,m apart. Each chaser has per-axis linear and angular acceleration limits of 0.005\,m/s$^2$ and 0.02\,rad/s$^2$, and controls its position and orientation to dock under realistic constraints, including bounds on relative velocity and angular rate, as well as keep-out limits for collisions. Safety is enforced by high-order control barrier functions (HOCBFs). The work extends single-agent Proximal Policy Optimisation (PPO) docking to the multi-agent setting using Multi-Agent PPO (MAPPO) with full attitude motion. Each agent's learned policy observes only its own state and the state of its two nearest neighbours. The lack of complete observability reflects the communication constraints of a spacecraft swarm. The learned policy is combined with a quadratic-programming safety filter that minimally modifies the commands to enforce inter-agent separation, a range-dependent approach-speed limit and a target keep-out volume. Over $5000$ Monte Carlo episodes across five seeds, the system achieves a ${99.54\%}$ all-agents-docked success rate at a ${4\,cm}$ position and ${2^\circ}$ attitude capture gate, with {zero} inter-agent and target contacts, at a per-agent $\Delta v$ cost $127\%$ higher than a collision-agnostic linear-quadratic regulator (LQR) reference trajectory, which includes the cost of collision-avoidance manoeuvres. When the same reference LQR is evaluated with the safety filter, the fleet deadlocks. It avoids all inter-agent collisions but achieves no successes, demonstrating that the filter improves safety but not performance. A policy trained without the CBF filter does not advance past the easiest curriculum gate of $0.15$\,m in $25$ million frames, and achieves ${0.10\%}$ success when the filter is implemented during evaluation. It is found that the filter must be present during training for the task to be learned at all in this configuration.
\end{abstract}

\tableofcontents

\section{Introduction}

Spacecraft docking and proximity operations are essential manoeuvres in space missions. Successful docking requires the spacecraft to execute highly accurate and precise manoeuvres to ensure proper alignment and safety. With the advent of complex missions, such as in-orbit servicing and debris removal, robust autonomous docking capabilities are becoming increasingly important. In such missions, guidance, navigation, and control (GNC) algorithms for docking will require higher levels of autonomy to address challenges such as varying constraints, target motion, and uncertain dynamics~\cite{b1}. Additionally, the use of multiple small satellites is emerging as a cost-effective solution for various space exploration missions~\cite{b13}. In particular, the NASA On-Orbit Satellite Servicing Study describes servicing concepts with fleets of servicers and groups of small inspection satellites~\cite{b2}. Additionally, mission concepts exist where smaller satellites are deployed from a central spacecraft~\cite{parikh_multiagent_cbf}, which can later dock back~\cite{underwood_aarest,b13}. These missions will require improvements in coordinated GNC algorithms~\cite{b14}.

Docking is a precision manoeuvre that needs to be performed under many constraints. These include low-thrust restrictions, no-go zones, limited on-board computer (OBC) resources, and fuel limitations. These restrictions are often increasingly restrictive for smaller spacecraft. Traditional methods for docking control are restrictive and inflexible in scenarios where model identification is difficult, and multiple spacecraft may be present, such as in-orbit servicing. Various traditional control methods have been developed to address this issue~\cite{b3}. Boyarko et al.~\cite{b4} developed minimum-time and energy rendezvous trajectories with a tumbling object. Similarly, Jewison and Miller~\cite{b6} successfully generated probabilistically optimal trajectories under significant uncertainties. However, the high computational cost of the method by Boyarko et al. makes it infeasible for real-time applications. Model predictive control (MPC) has also been implemented for docking under path and control constraints by Weiss et al.~\cite{b5}, although only for translational motion. However, such MPC methods are less flexible when dealing with model uncertainties and incur high computational costs. Consequently, reinforcement learning (RL) has been suggested as a potential improvement to traditional methods. RL involves learning a policy to update actions following observations. Due to its model-free framework, it is better suited to handle uncertainty~\cite{b10}. The motivation for using RL for docking is to generate a policy implementable as a feedback control law. This control law should require minimal computational effort and memory and be robust to initial conditions. In contrast, standard trajectory generation techniques must be recalculated when deviations occur from the standard scenario. Recently, RL has been successfully implemented for spacecraft docking manoeuvres in simulation. Broida and Linares~\cite{b7} accomplished 3-degree-of-freedom (DOF) rendezvous trajectories using RL with proximal policy optimisation (PPO). This was successfully extended to 6-DOF by Oestreich et al.~\cite{b8}. Similarly, Hovell and Ulrich developed a deep RL solution for spacecraft proximity operations and docking~\cite{Hovell_Ulrich_2021}.

However, the use of RL for simultaneous docking of multiple spacecraft is underexplored. Given the advantages of small spacecraft for servicing and exploration, it is likely that future missions will require multi-agent docking capabilities. Due to communication and resource constraints in space, spacecraft swarms will often have to implement decentralised policies with limited information on other agents. The purpose of this research is to build on prior 3-DOF research~\cite{pilav_3dof} by extending multi-agent reinforcement learning (MARL) docking to 6-DOF.

Despite the advantages of RL, it provides no safety guarantees and simply maximises the expected return. Reward shaping can make safety violations rare without bounding them~\cite{garcia_safe_rl_survey}. Control barrier functions (CBFs) can be used to ensure the system remains in a certified safe set~\cite{ames_cbf_theory}. The derived conditions are control affine and can be imposed as linear inequalities in a quadratic program (QP) that maps the RL policy's action onto the safe set~\cite{ames_cbf_qp}. The QP is cheap enough to implement on-board while being minimally invasive. Using CBFs as a run-time assurance (RTA) filter~\cite{hobbs_rta} has been demonstrated for single-agent docking and inspection where velocity and keep-out constraints are enforced~\cite{dunlap_rta_rl,dunlap_6dof_inspection_rta}. Related work also addresses the high-relative-degree constraints and actuator constraints~\cite{xiao_belta_hocbf,breeden_input_constraints}. In addition to the safety guarantees during runtime, CBFs can be implemented during training as the barrier restricts exploration to the safe set, which can accelerate early learning~\cite{cheng_end_to_end_safe_rl}. However, this can increase the sample complexity and the policy may become dependent on the filter~\cite{hamilton_rta_ablation}.

The contributions of this paper are as follows:
\begin{enumerate}
    \item A decentralised multi-agent reinforcement learning policy for the
          simultaneous 6-DOF docking of 9 chaser spacecraft, trained under Multi-Agent Proximal Policy Optimisation (MAPPO) with relative Clohessy--Wiltshire
          translational dynamics and quaternion attitude kinematics.
    \item A decentralised high-order control barrier function (HOCBF) safety filter,
          implemented as a per-agent quadratic program, enforcing safety through pairwise responsibility sharing~\cite{wang_safety_barrier_certificates}. The filter is used during both training and evaluation.
    \item A study of the interaction between the learned policy and
          the safety filter, where the policies trained with and without the
          filter are evaluated.
\end{enumerate}

\section{Background}
\label{sec:background}

\subsection{Reinforcement Learning}
RL is a subset of machine learning in which an intelligent agent learns to map observations to actions in a dynamic environment to maximise reward across experienced trajectories~\cite{sutton_barto}. RL is modelled as a Markov decision process with a state space \(\mathcal{S}\), action space \(\mathcal{A}\), and state transition distribution
\[
P(x_{t+1}\mid x_t, u_t),
\]
and reward function
\[
r(x_t, u_t),
\]
where state \(x\in \mathcal{S}\), control input \(u\in \mathcal{A}\), and \(t\) is the discrete time-step index.  The agent learns a policy by repeatedly interacting with the environment through numerous trajectories.  This can be in a simulated or a real environment where the agent receives rewards based on the action taken at each time step.  The learning process results in a policy
\[
\pi_{\theta}(u_t\mid x_t)
\]
which is a conditional probability distribution dependent on the parameter vector \(\theta\).

One episode with \(T\) steps results in a trajectory of state-action pairs, denoted as
\[
\tau = [\,x_0, u_0, \ldots, x_T, u_T\,].
\]
Rewards received at successive time steps are discounted to accommodate infinite-horizon problems.  The discounted sum of rewards over the trajectory is
\[
r(\tau) \;=\; \sum_{t=0}^{T} \gamma^{t}\,r(x_t, u_t),
\]
where \(\gamma\in(0,1)\) is the discount factor.  RL aims to maximise the expected discounted sum of rewards for the agent across all trajectories:
\[
\mathbb{E}_{p_{\theta}(\tau)}\bigl[r(\tau)\bigr]
\;=\;\int_{\tau} r(\tau)\,p_{\theta}(\tau)\,\mathrm{d}\tau.
\]
The policy's conditional distribution has a variance associated with it, which is reduced as the learning progresses to encourage exploitation.  After the learning process is complete, a deterministic action is chosen during implementation by setting the variance to zero.

\subsection{Proximal Policy Optimisation}

The Proximal Policy Optimisation (PPO) algorithm is used for this reinforcement
learning problem~\cite{PPO}. PPO is a model-free, actor-critic method that
utilises a clipped surrogate objective function, effectively implementing a
trust region. This approach reduces the risk of learning divergence, enhancing
the policy update stability. The policy that selects actions (the actor) and a
state-value function that evaluates the visited states (the critic) are learned
concurrently. PPO utilises the state-value function \(V^\pi_w(x_t)\), estimating
the sum of future discounted rewards starting from the current state and using
the current policy. The parameter vector \(w\) of this function is unknown and
is learned simultaneously with the policy parameter vector \(\theta\). The
advantage function is defined as the difference between the empirical rewards
received during the learning process and the state-value function's estimate:
\[
V^\pi_w(x_t) \;=\; \mathbb{E}_\pi\!\Bigl[\sum_{k=t}^T \gamma^{\,k-t}\,r_k(x_k, u_k)\,\Bigm|\,x_t\Bigr].
\]
\[
A^\pi_w(x_t, u_t) \;=\; \sum_{k=t}^T \gamma^{\,k-t}\,r_k(x_k, u_k)\;-\;V^\pi_w(x_t).
\]

The advantage is estimated using generalised advantage estimation (GAE). This applies a trace parameter \(\lambda_{\mathrm{GAE}}\) to trade bias against variance in the estimate~\cite{gae}. A value of \(\lambda_{\mathrm{GAE}} = 0.95\) is used here, which is typical for continuous control tasks.   %

The policy probability ratio is used to prevent overly large policy updates and
is defined as:
\[
p_t(\theta) \;=\;\frac{\pi_\theta(u_t\mid x_t)}{\hat{\pi}_\theta(u_t\mid x_t)},
\]

This compares the policy's probability of selecting a particular action before
and after an update. This enters into the PPO objective:
\[
\begin{aligned}
J(\theta) =\mathbb{E}_{p(\tau)}\!\bigl[\min\bigl(&p_t(\theta)\,A^\pi_w(x_t,u_t),\\
&\mathrm{clip}[p_t(\theta),\epsilon]\,A^\pi_w(x_t,u_t)\bigr)\bigr].
\end{aligned}
\]

The clip operator uses a parameter \(\epsilon\in(0,1)\) to bound the ratio:
\[
\mathrm{clip}[p_t(\theta),\epsilon] =
\begin{cases}
1 - \epsilon, & \text{if } p_t(\theta) < 1 - \epsilon,\\[6pt]
1 + \epsilon, & \text{if } p_t(\theta) > 1 + \epsilon,\\[6pt]
p_t(\theta), & \text{otherwise}.
\end{cases}
\]

To learn the state-value function, a cost function \(L(w)\) is minimised,
defined as the squared error between the value estimate and the empirical
return. Together with \(J(\theta)\), one performs gradient ascent/descent on
\(\theta\) and \(w\).  The following updates are used:
\[
\theta^+ = \theta^- \;+\;\beta_\theta\,\nabla_\theta J(\theta)\bigl\rvert_{\theta=\theta^-},
\]
\[
w^+ = w^- \;-\;\beta_w\,\nabla_w L(w)\bigl\rvert_{w=w^-},
\]
where \(\beta_\theta\) and \(\beta_w\) are the policy and value-function learning
rates, respectively. The values of \(\epsilon\), \(\lambda_{\mathrm{GAE}}\), the entropy
coefficient and the number of epochs per update are in line with established practice~\cite{andrychowicz_what_matters,PPO}.

The policy is a Gaussian conditioned on the observation. Its samples are passed through a hyperbolic-tangent function, which maps them onto bounded limits~\cite{haarnoja_sac}:
\begin{equation}
\begin{gathered}
\pi_\theta(\mathbf{u}\mid\mathbf{o}) = \tanh\!\big(\mathcal{N}(\boldsymbol{\mu}_\theta(\mathbf{o}),\,\boldsymbol{\sigma}_\theta^2(\mathbf{o}))\big),
\\ \boldsymbol{\sigma}\in[\sigma_{\min},\sigma_{\max}]
\end{gathered}
\end{equation}

\(\boldsymbol{\sigma}_\theta\) is constrained to the interval
\([\sigma_{\min},\sigma_{\max}]\). The lower bound preserves an exploration floor, preventing an early policy collapse onto a deterministic action, and the upper bound prevents large-magnitude standard deviations that are destabilising during early training.

\subsection{Multi-Agent Reinforcement Learning}

MARL can take three forms: centralised
training and execution (CTE), centralised training for decentralised execution
(CTDE), and decentralised training and execution (DTE). CTE performs well but
becomes less scalable as the action and observation spaces grow~\cite{b11}. This makes
centralised execution unsuitable for spacecraft swarms. In space, communication
is limited, and a decentralised approach is preferred. CTDE promises to be
effective~\cite{b11,lowe_maddpg}. During training, agents leverage a centralised
critic to learn coordinated policies using full system information. However,
each agent executes a policy whose actions are based
solely on each agent's local observations~\cite{b11}. This suits the
communication constraints in space and enhances cooperation and scalability.
Recent research on CTDE shows that this approach efficiently handles cooperative multi-agent tasks, making it well-suited for autonomous multi-spacecraft docking. For example, Chen et al.~\cite{b12} developed a MARL model for path finding, a similar application to
multi-agent docking.

\subsection{Multi-Agent Proximal Policy Optimisation (MAPPO)}
The effectiveness and feasibility of MAPPO on cooperative multi-agent tasks were
demonstrated by Yu et al.~\cite{MAPPO}. It was concluded that, with
minimal modifications and tuning from PPO, MAPPO can achieve strong results with
a comparable number of samples to those of off-policy methods across a variety of
cooperative multi-agent tasks. Given the success of PPO in spacecraft docking
problems, MAPPO is the MARL algorithm of choice for this study, as it extends
PPO. The BenchMARL implementation of MAPPO~\cite{benchmarl}, built on TorchRL, is used for
this study.

MAPPO uses a centralised value function and decentralised policies, following the
CTDE structure. Two separate neural networks are trained: \(\pi_{\theta}(u_i\mid o_i)\)
for the policy, and \(V_{w}(s)\) for the value function. \(V_{w}(s)\) is used only
during training, allowing it to incorporate extra global
information not present in the agent's local observation~\cite{MAPPO}.

The overall system is modelled as a decentralised partially observable Markov
decision process (DEC-POMDP)~\cite{markov}. A DEC-POMDP is defined by
\[
\langle \mathcal{S}, \mathcal{A}, O, R, P, n, \gamma \rangle.
\]
\(\mathcal{S}\) is the state space.  \(\mathcal{A}\) is the shared action space for each agent \(i\).  \(o_i = O(s; i)\) is the local observation for agent \(i\) at global state \(s\).  \(P(s'\mid s, \mathbf{U})\) denotes the transition probability from \(s\) to \(s'\) given the joint action
\[
\mathbf{U} = \bigl(u_1, \dots, u_n\bigr)
\]
for all \(n\) agents.  \(R(s, \mathbf{U})\) denotes the reward function. In this work, each agent receives its own reward $r_i$ of the same form.  \(\gamma\) is the discount factor.  Agents use a policy
\[
\pi_{\theta}(u_i \mid o_i)
\]
parameterised by \(\theta\) to produce an action \(u_i\) from the local observation \(o_i\), and jointly optimise the discounted accumulated reward
\[
J(\theta)
= \mathbb{E}_{\mathbf{U}^t, s^t}\!\Bigl[\sum_{t} \gamma^{t}\,R(s^{t}, \mathbf{U}^{t})\Bigr]
\]
where
\[
\mathbf{U}^t = \bigl(u^t_{1}, \dots, u^t_{n}\bigr)
\]
is the joint action at time step \(t\)~\cite{MAPPO}.

The agents in the problem are homogeneous, meaning that they have identical observation and action spaces. A centralised critic is used, and the actor parameters are shared across agents. Therefore, a single policy is evaluated with each agent's local observations. Parameter sharing is standard for homogeneous agents as it improves sample efficiency~\cite{MAPPO,params,gupta_param_sharing}.

\subsection{Control Barrier Functions}

A control barrier function certifies that a system remains within a safe set for all times~\cite{ames_cbf_theory}. Safety is a property of the whole trajectory. It is guaranteed by construction and not achieved asymptotically. The formulation applies to control-affine systems:
\begin{equation}
    \dot{\mathbf{x}} = f(\mathbf{x}) + g(\mathbf{x})\mathbf{u}.
\end{equation}
Importantly, the Clohessy--Wiltshire (CW) dynamics take this form with a constant \(g(\mathbf{x})\)~\cite{CLOHESSY_WILTSHIRE_1960}. The safe set \(\mathcal{C}\) is defined as the zero-superlevel set of a
continuously differentiable constraint function \(h : \mathcal{X} \to \mathbb{R}\),
\begin{equation}
    \mathcal{C} = \{\mathbf{x}\in\mathcal{X} : h(\mathbf{x}) \geq 0\}.
\end{equation}
The function \(h\) is a control barrier function for \(\mathcal{C}\) if there exists an extended class-\(\mathcal{K}\) function \(\alpha\) where
\begin{equation}
    \sup_{\mathbf{u}\in\mathcal{U}}\left[L_f h(\mathbf{x}) + L_g h(\mathbf{x})\mathbf{u}\right] \geq -\alpha\big(h(\mathbf{x})\big),
\end{equation}
holds for all \(\mathbf{x}\in\mathcal{X}\). The Lie derivatives of \(h\) along \(f\) and \(g\) are defined to be \(L_f h = \nabla h^\top f\) and \(L_g h = \nabla h^\top g\).
\(\mathcal{C}\) is rendered forward invariant by any locally Lipschitz controller satisfying this condition~\cite{ames_cbf_theory}.
A simple linear class-\(\mathcal{K}\) function is used in this work,
\begin{equation}
    \alpha(h) = \lambda h, \qquad \lambda > 0,
\end{equation}
where \(\lambda\) sets how aggressively the constraint is enforced.

The control input is acceleration, which does not appear in the first derivative of the constraints defined in position. In the target and inter-agent separation constraints, it is absent.
\begin{equation}
    h_{ij}(\mathbf{x}) = \|\mathbf{r}_i - \mathbf{r}_j\|^2 - D_s^2,
\end{equation}
\begin{equation}
    \dot{h}_{ij} = 2(\mathbf{r}_i - \mathbf{r}_j)^\top(\mathbf{v}_i - \mathbf{v}_j).
\end{equation}
However, the approach speed limit,
\begin{equation}
    h_v(\mathbf{x}) = \nu_0 + \nu_1 s_i - \|\mathbf{v}_i\|,
\end{equation}
where $s_i$ is the axial gap to the target face, has relative degree one. Thus, the acceleration appears in the \(\dot{h}_v\) term. Therefore, the constraints are of mixed relative degree and must be handled separately.

Dependence on the control input is created by defining a chain of functions. Each function is a derivative of the previous with the addition of a class-\(\mathcal{K}\) function~\cite{xiao_belta_hocbf,nguyen_ecbf}.
\begin{align}
    \psi_0(\mathbf{x}) &= h(\mathbf{x}), \\
    \psi_1(\mathbf{x}) &= \dot{\psi}_0(\mathbf{x}) + \alpha_1\big(\psi_0(\mathbf{x})\big), \\
    \psi_2(\mathbf{x}) &= \dot{\psi}_1(\mathbf{x}) + \alpha_2\big(\psi_1(\mathbf{x})\big).
\end{align}
For the positional constraints, the input acceleration appears in \(\psi_2\) leading to the \(\psi_2(\mathbf{x}) \geq 0\) condition being control affine. This makes the intersection of the zero-superlevel sets of \(\psi_0\) and \(\psi_1\) forward invariant~\cite{xiao_belta_hocbf}.

The safe input closest to the nominal command is the solution of a quadratic program~\cite{ames_cbf_qp},
\begin{equation}
\begin{aligned}
    \mathbf{u}^* = \arg\min_{\mathbf{u}\in\mathcal{U}} \quad & \|\mathbf{u} - \mathbf{u}_{\mathrm{nom}}\|^2 \\
    \textrm{s.t.} \quad & C(\mathbf{x})\mathbf{u} \leq b(\mathbf{x}),
\end{aligned}
\end{equation}
where the rows of \(C\) and \(b\) embed the constraints from the above chain. The program runs once per control loop~\cite{breeden_sampled_data} and is sufficiently cheap for on-board use. The safe command is held constant between the controller steps. Therefore, the condition is only enforced during the control decisions and is not guaranteed without a margin between them~\cite{breeden_sampled_data}. The actuator limits enter via the input set where \(\mathcal{U} = \{\mathbf{u} : \|\mathbf{u}\|_\infty \leq \bar{a}\}\) is the actuator box. It is worth noting that the actuator limits can make the QP infeasible~\cite{breeden_input_constraints,agrawal_input_cbf}.

For multi-agent systems, pairwise barrier certificates can be used to constrain the separation of each pair. Responsibility can be shared equally by two agents in a pair, where each agent can solve its own QP~\cite{wang_safety_barrier_certificates}. Multi-agent CBFs have been successfully applied to satellite servicing~\cite{parikh_multiagent_cbf}. In this work, high-order barrier functions operate with a pairwise responsibility split and a learned policy, largely avoiding deadlocks, a known limitation of CBF-QP filters~\cite{grover_deadlock}.

\section{Problem Formulation}
\label{sec:problem}
\begin{figure*}[t]
\centering
\includegraphics[width=\linewidth]{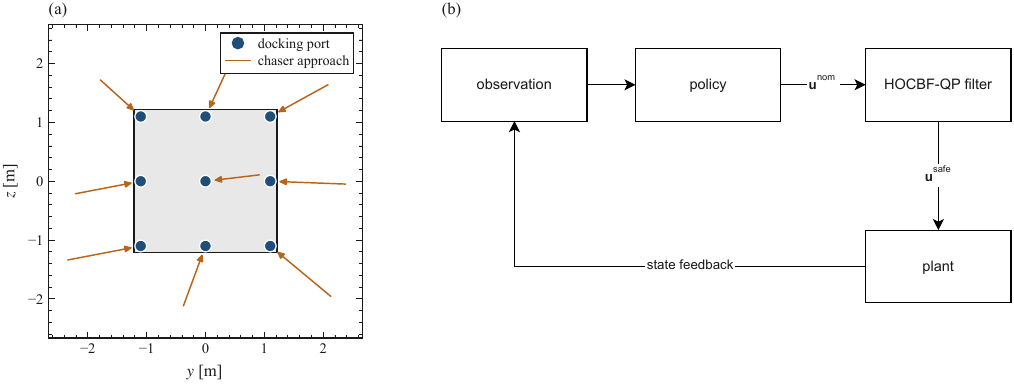}
\caption{Problem setting and control architecture. (a)~The target's docking face with illustrative chaser approach directions. (b)~Per-agent control loop.}
\label{fig:system}
\end{figure*}

Figure~\ref{fig:system} shows the problem setting and the control architecture.

\subsection{Relative Translational Dynamics}
Clohessy--Wiltshire equations in the target-centred Hill frame are used for the translational dynamics, where $x$ is radial, $y$ is along-track, and $z$ is cross-track.
\begin{align}
\ddot{x} &= 3n^{2}x + 2n\dot{y} + a_x, \\
\ddot{y} &= -2n\dot{x} + a_y, \\
\ddot{z} &= -n^{2}z + a_z,
\end{align}
where $n=\sqrt{\mu/R_{\mathrm{orb}}^{3}}$ is the mean motion of the target's circular orbit of radius $R_{\mathrm{orb}}$ and $\mu$ is the Earth's gravitational parameter~\cite{CLOHESSY_WILTSHIRE_1960,hill_1878}.
In state-space form, with $\mathbf{x}_i=[\mathbf{r}_i^\top\;\mathbf{v}_i^\top]^\top$,
\begin{equation}
\dot{\mathbf{x}}_i = A\mathbf{x}_i + B\mathbf{a}_i,
\end{equation}
where,
\begin{equation}
\setlength{\arraycolsep}{2pt}
A=\begin{bmatrix}
0&0&0&1&0&0\\
0&0&0&0&1&0\\
0&0&0&0&0&1\\
3n^{2}&0&0&0&2n&0\\
0&0&0&-2n&0&0\\
0&0&-n^{2}&0&0&0
\end{bmatrix},
\quad
B=\begin{bmatrix}
0&0&0\\0&0&0\\0&0&0\\
1&0&0\\0&1&0\\0&0&1
\end{bmatrix}.
\end{equation}

\subsection{Attitude Dynamics}
Attitude is represented by the unit quaternion~\cite{markley_crassidis}
$\mathbf{q}_i=[q_{w}\;\mathbf{q}_{v}^\top]^\top$ with kinematics
\begin{equation}
\dot{\mathbf{q}}_i = \tfrac{1}{2}\,\mathbf{q}_i \otimes
\begin{bmatrix}0\\ \boldsymbol{\omega}_i\end{bmatrix},
\qquad
\dot{\boldsymbol{\omega}}_i = \boldsymbol{\alpha}_i,
\end{equation}
where $\boldsymbol{\alpha}_i$ is the angular acceleration. The policy directly commands the angular acceleration. A lower-level controller that maps the demanded acceleration to torque with a known inertia, compensating for the gyroscopic term, is assumed. The inertia uncertainty is represented by the actuation errors below. The
attitude error relative to the target attitude is
$\delta\mathbf{q}_i=\mathbf{q}_{i,\mathrm{tar}}^{-1}\otimes\mathbf{q}_i$, with its sign chosen so that $\delta q_{w,i}\geq0$. This selects the shorter rotation, and the scalar error angle used is~\cite{markley_crassidis}
\begin{equation}
\phi_i = 2\,\mathrm{atan2}\big(\|\delta\mathbf{q}_{v,i}\|,\;\delta q_{w,i}\big).
\end{equation}

\subsection{State, Action and Observation Spaces}
The state and action space of agent $i$ is
\begin{equation}
\mathbf{s}_i=\begin{bmatrix}
\mathbf{r}_i\\ \mathbf{v}_i\\ \mathbf{q}_i\\ \boldsymbol{\omega}_i
\end{bmatrix}\in\mathbb{R}^{13},
\qquad
\mathbf{u}_i=\begin{bmatrix}
\mathbf{a}_i\\ \boldsymbol{\alpha}_i
\end{bmatrix}\in\mathbb{R}^{6}.
\end{equation}
The policy outputs a normalised command $\tilde{\mathbf{u}}_i\in[-1,1]^{6}$ which is
scaled to actuator limits,
\begin{equation}
\mathbf{a}_i=\bar{a}\,\tilde{\mathbf{u}}_{i,1:3},\quad
\boldsymbol{\alpha}_i=\bar{\alpha}\,\tilde{\mathbf{u}}_{i,4:6},
\end{equation}
with $\bar{a}=5\times10^{-3}\,\mathrm{m/s^2}$ and
$\bar{\alpha}=2\times10^{-2}\,\mathrm{rad/s^2}$.

Each agent observes only its local state and the state of its two nearest neighbours:
\begin{equation}
\mathbf{o}_i=
\begin{bmatrix}
(\mathbf{r}_{i}^{\mathrm{port}}-\mathbf{r}_i)/\ell_r \\[2pt]
\mathbf{v}_i/\ell_v \\[2pt]
2\,\delta\mathbf{q}_{v,i} \\[2pt]
\boldsymbol{\omega}_i \\[2pt]
\big\{(\mathbf{r}_j-\mathbf{r}_i)/\ell_r^{n},\;(\mathbf{v}_j-\mathbf{v}_i)/\ell_v^{n}\big\}_{j\in\mathcal{N}_i} \\[2pt]
\mathbf{c}_i
\end{bmatrix}
\in\mathbb{R}^{26},
\label{eq:obs}
\end{equation}
where $\ell_r=10$\,m and $\ell_v=1$\,m/s scale the agent's own state, and $\ell_r^{n}=2$\,m and $\ell_v^{n}=0.5$\,m/s scale the neighbours so the close-range distances remain visible to the policy. $\mathcal{N}_i$ is the set of the
$K=2$ nearest neighbours ordered by range.

$K$ is small as inter-agent communication is a limited resource on a spacecraft swarm, and it defines what each agent has to receive to act. However, the safety filter is not restricted and is given access to every agent's state. It constrains every pair, which enables the pairwise responsibility split discussed in Section~\ref{sec:safety}. Therefore, the agents learn coordination from local information, while safety is enforced for the swarm. In a larger swarm, this would not be possible, but also not required. The number of chasers that can simultaneously constrain one chaser is determined by the local density and not the fleet size. Agents operate with a $D_s$ keep-out distance from each other. Therefore, a fixed number of agents can occupy the neighbourhood where the filter would be active. In this formulation, all 8 other agents can be relevant. In a larger swarm, most agents would be far enough apart to be ignored by the filter without a loss of guarantee. The per-agent filter rows would saturate instead of growing with $N$.

$\mathbf{c}_i\in\mathbb{R}^{2}$ is
the safety filter observation
\begin{equation}
\mathbf{c}_i=\begin{bmatrix}
(\|\Delta\mathbf{p}_{i}^{\mathrm{nn}}\|-D_s)/\ell_g\\
\|\mathbf{u}_{i,t-1}^{\mathrm{safe}}-\mathbf{u}_{i,t-1}^{\mathrm{nom}}\|
\end{bmatrix},
\end{equation}
where $\Delta\mathbf{p}_{i}^{\mathrm{nn}}$ is the relative position of the nearest neighbour with the normalising scale $\ell_g=1.5$\,m and the second entry is the filter intervention of the previous step.
Prior research has successfully trained policies without providing observability of the filter~\cite{dunlap_6dof_inspection_rta,hamilton_rta_ablation}. However, it has been shown that a policy without knowledge of the filter can behave conservatively~\cite{yang_cbf_rl}. Therefore, $\mathbf{c}_i$ is included. In no-CBF ablations, the intervention entry is set to zero while the geometric entry is untouched.

\subsection{Sensing Model}
The observation in~\eqref{eq:obs} contains the measured relative state, not the true state. In close-proximity operations, typically a dedicated relative-navigation sensor measures the relative chaser-to-target pose directly~\cite{opromolla_pose_review,docking_spec_2}. These sensors are imperfect, and they are modelled as such.

The vision-based sensor providing position, velocity and attitude is treated separately from the rate gyro. The measurement quality of the former depends on the relative distance to the tracked object.

For a tracked object at range $\rho$, each vision sensor measurement
$\mathbf{x}\in\{\mathbf{r},\mathbf{v},2\delta\mathbf{q}_v\}$ is measured as
\begin{equation}
\begin{gathered}
\tilde{\mathbf{x}}=\mathbf{x}+\mathbf{b}_{\mathbf{x}}+\boldsymbol{\eta}_{\mathbf{x}},
\qquad
\boldsymbol{\eta}_{\mathbf{x}}\sim\mathcal{N}\!\big(\mathbf{0},\,\sigma_{\mathbf{x}}^{2}(\rho)\,\mathbf{I}_3\big),\\[2pt]
\sigma_{\mathbf{x}}(\rho)=\sigma_{\mathbf{x}}^{0}+\kappa_{\mathbf{x}}\,\rho,
\end{gathered}
\label{eq:vision_noise}
\end{equation}
with a range-dependent standard deviation reflecting real relative navigation sensors~\cite{docking_spec_2}. The gyro model is as follows,
\begin{equation}
\tilde{\boldsymbol{\omega}}=\boldsymbol{\omega}+\mathbf{b}_{\omega}+\boldsymbol{\eta}_{\omega},
\qquad
\boldsymbol{\eta}_{\omega}\sim\mathcal{N}(\mathbf{0},\sigma_{\omega}^{2}\mathbf{I}_3).
\label{eq:gyro_noise}
\end{equation}
The biases $\mathbf{b}_{(\cdot)}\sim\mathcal{N}(\mathbf{0},\sigma_{b,(\cdot)}^{2}\mathbf{I}_3)$
of each agent are drawn once per episode and held constant. The biases dominate the error budget once the noise averages out over an episode.

The vision sensor is subject to dropout. At each step and for each tracked object, the sensing is unavailable with probability $p_{\mathrm{drop}}=0.01$, in which case the previous measurement is held. The gyro is exempt from the dropouts.

\begin{table}[htbp]
\centering
\caption{\textbf{Sensing model parameters.}}
\label{tab:sensing}
\tablestyle
\begin{tabular}{|l|c|c|c|}
\hline
\textbf{Quantity (unit)} & $\boldsymbol{\sigma^{0}}$ & $\boldsymbol{\kappa}$ & $\boldsymbol{\sigma_{b}}$ \\
\hline\hline
\multicolumn{4}{|l|}{\textit{Vision}} \\
Position (m)         & $4.0\times10^{-3}$ & $1.0\times10^{-3}$ & $3.0\times10^{-3}$ \\
Velocity (m/s)       & $1.0\times10^{-3}$ & $3.0\times10^{-4}$ & $5.0\times10^{-4}$ \\
Attitude (rad)       & $2.8\times10^{-3}$ & $5.0\times10^{-4}$ & $1.7\times10^{-3}$ \\
\hline
\multicolumn{4}{|l|}{\textit{Gyro}} \\
Angular rate (rad/s) & $1.0\times10^{-4}$ & ---                & $2.0\times10^{-4}$ \\
\hline
\end{tabular}
\end{table}

The sensing model parameters in Table~\ref{tab:sensing} are chosen to be conservative compared to typical commercial off-the-shelf (COTS) CubeSat sensors~\cite{docking_spec_2,pg400_datasheet,nasa_soa_2026}. It is assumed that the gyro zero-rate offset is calibrated before the approach, as the uncalibrated offset can be as high as $1^\circ$/s~\cite{pg400_datasheet}.
During evaluation, the policy and the filter both receive the noisy measurements. However, the filter is supplied the true state during training to confine the learning to the safe set as much as possible without the effect of the sensor uncertainties as the policy is forming.

Robustifying the barrier certificate itself to Gaussian state uncertainty is a distinct problem and is outside the scope of this work~\cite{parikh_multiagent_cbf,cosner_mrcbf,clark_stochastic_cbf}.

\subsection{Actuation Model}
\label{sec:actuation}
The demanded actuation is not the actuation output due to inbuilt uncertainties. For a
desired acceleration $\mathbf{u}$, the executed command is
\begin{equation}
\mathbf{u}^{\mathrm{exec}}
= \mathbf{R}(\delta)\,
\big[(\mathbf{1}+\mathbf{s}+\boldsymbol{\eta})\odot\mathbf{u}\big],
\label{eq:actuator}
\end{equation}
where $\mathbf{s}\sim\mathcal{N}(\mathbf{0},\sigma_s^2\mathbf{I}_3)$ is a
per-episode scale-factor error for each axis which has an identical effect to mass uncertainty. $\boldsymbol{\eta}\sim
\mathcal{N}(\mathbf{0},\sigma_\eta^2\mathbf{I}_3)$ is a per-dynamics-substep scale jitter, and
$\mathbf{R}(\delta)$ is a per-episode rotation of angle
$\delta\sim\mathcal{N}(0,\sigma_\delta^2)$ about a random axis,
representing thruster misalignment. $\mathbf{R}$ changes the spacecraft's intended direction of acceleration by producing an off-axis force. The angular actuation model uses the same model with independent draws. The error magnitudes of the two cases are given in Table~\ref{tab:actuator_model}.

\begin{table}[htbp]
\centering
\caption{\textbf{Actuation error magnitudes.}}
\label{tab:actuator_model}
\tablestyle
\begin{tabular}{|l|c|c|c|}
\hline
\textbf{Case} & \textbf{Scale $\boldsymbol{\sigma_s}$} & \textbf{Jitter $\boldsymbol{\sigma_\eta}$} & \textbf{Misalign.\ $\boldsymbol{\sigma_\delta}$} \\
\hline\hline
Typical & $2.5\%$ & $1\%$ & $0.5^\circ$ \\
High    & $10\%$  & $5\%$ & $2^\circ$ \\
\hline
\end{tabular}
\end{table}

The perturbation acts outside the filter's knowledge, weakening the constraint satisfaction. However, the inbuilt margin of the CBF can reduce the frequency of unsafe behaviour. The policies are trained with exact actuation, which is also used in the Monte Carlo evaluation.

\subsection{Docking Criteria}

The docking tolerances in Table~\ref{tab:criteria} are representative of CubeSat docking operations but are not tied to a specific mission. The position and speed tolerances are chosen to be looser than the values reported in the literature~\cite{docking_spec_1,docking_spec_2} due to the large distance the agents are expected to travel and the large sensing uncertainties, while the attitude tolerance matches that of Pirat et al.~\cite{docking_spec_2}. Still, the $4$\,cm position and $2^\circ$ attitude targets are difficult to achieve, and curriculum learning is utilised~\cite{bengio_curriculum,narvekar_curriculum_survey}. The position error docking tolerance starts at $0.15$\,m and the attitude gate at $10^\circ$. Both tighten together over eleven steps to $0.04$\,m and $2.00^\circ$.

\begin{table}[htbp]
\centering
\caption{\textbf{Successful docking conditions.}}
\label{tab:criteria}
\tablestyle
\begin{tabular}{|l|c|c|}
\hline
\textbf{Condition} & \textbf{Threshold} & \textbf{Units} \\
\hline\hline
Position error $\|\mathbf{r}_i^{\mathrm{port}}-\mathbf{r}_i\|$ & $\leq 0.04$ & m \\
Relative speed $\|\mathbf{v}_i\|$ & $\leq 0.10$ & m/s \\
Attitude error $\phi_i$ & $\leq 0.0349$ ($2^\circ$) & rad \\
Angular rate $\|\boldsymbol{\omega}_i\|$ & $\leq 0.05$ & rad/s \\
\hline
\end{tabular}
\end{table}

\section{Reward Function}
\label{sec:reward}

The per-agent reward is
\begin{align}
r_i =\;& k_p\,(d_{i,t-1}-d_{i,t}) \;-\; k_t \;-\; k_v\|\mathbf{v}_i\|^2 \notag\\
&+\; k_c\big(\Phi_{i,t}-\Phi_{i,t-1}\big) \notag\\
&-\; \big(k_a\|2\delta\mathbf{q}_{v,i}\|^{2}+k_\omega\|\boldsymbol{\omega}_i\|^{2}\big) \notag\\
&+\; k_b\big(1+w_d\,\zeta_i\big)\,\mathds{1}[\text{newly captured}] \notag\\
&-\; \Gamma_i^{\mathrm{target}} \;-\; \Gamma_i^{\mathrm{inter}} \;-\; k_f\|\mathbf{u}_i^{\mathrm{safe}}-\mathbf{u}_i^{\mathrm{nom}}\|^{2} \notag\\
&-\; \big(w_v\,\Delta v_{i,t} \;+\; w_\omega\,\Delta\omega_{i,t}\big),
\end{align}
where $d_{i}=\|\mathbf{r}_i^{\mathrm{port}}-\mathbf{r}_i\|$. The propellant
terms are the integrals of the control executed following the safety filter. Therefore, they include corrections from the CBF.
\begin{equation}
\begin{gathered}
\Delta v_{i,t}=\!\int_{t}^{t+\Delta t}\!\!\|\mathbf{a}_i^{\mathrm{exec}}(\tau)\|\,\mathrm{d}\tau,
\\
\Delta\omega_{i,t}=\!\int_{t}^{t+\Delta t}\!\!\|\boldsymbol{\alpha}_i^{\mathrm{exec}}(\tau)\|\,\mathrm{d}\tau,
\end{gathered}
\label{eq:deltav}
\end{equation}

The arrive-and-stop potential and the capture depth are defined as follows:
\begin{equation}
\Phi_i=\underbrace{\Big[1-\tfrac{d_i}{R_c}\Big]_0^1}_{\text{near}}\cdot
\underbrace{\Big[1-\tfrac{\|\mathbf{v}_i\|}{v_{\max}}\Big]_0^1}_{\text{slow}},
\qquad
\zeta_i=\Big[1-\tfrac{d_i}{d_{\mathrm{tol}}}\Big]_0^1,
\end{equation}
where $[\,\cdot\,]_0^1$ denotes clipping to $[0,1]$. The arrive-and-stop potential encourages slowing down near the target, preventing early rushes, and the capture depth gives higher rewards to closer captures. The shaping radius shrinks from $0.6$\,m initially to $0.2$\,m at the final $4$\,cm gate. The progress and arrive-and-stop terms are differences of potentials, following potential-based shaping~\cite{ng_reward_shaping}.

The collision penalties use a smooth ramp, where
$\ast\in\{\mathrm{target},\,\mathrm{inter}\}$,
\begin{equation}
\begin{split}
\Gamma_i^{\ast} = {}& C^{\ast}\,\sin\!\Big(\tfrac{\pi}{2}\,\big[\tfrac{r_s-r}{r_s-r_h}\big]_0^1\Big)\\
&+ C_{\mathrm{term}}\,\mathds{1}[\text{terminal contact}],
\end{split}
\end{equation}
where $r$ is the distance to the target or to the nearest agent, and $r_h$ and $r_s$ are the hard and soft collision distances. This reward prevents sharp gradient penalties, stabilising the algorithm. The agents can gain valuable experience outside the hard collision distance when there is no filter. If the hard collision distance is breached, the episode is terminated.

The term penalising the filter's intervention magnitude should be highlighted as it encourages the policy to learn around the filter rather than fight it~\cite{hamilton_rta_ablation}.

Table~\ref{tab:reward_params} displays the reward parameters.

\begin{table}[htbp]
\centering
\caption{\textbf{Reward coefficients.}}
\label{tab:reward_params}
\tablestyle
\begin{tabular}{|l|l|c|c|}
\hline
\textbf{Symbol} & \textbf{Meaning} & \textbf{Value} & \textbf{Units} \\
\hline\hline
\multicolumn{4}{|l|}{\textit{Dense shaping}}\\
$k_p$ & progress shaping & $1.5$ & --- \\
$k_t$ & time penalty & $0.01$ & step$^{-1}$ \\
$k_v$ & velocity penalty & $4.0$ & (m/s)$^{-2}$ \\
$k_c$ & arrive-and-stop & $10.0$ & --- \\
$R_c$ & shaping radius & $\max(4d_{\mathrm{tol}},\,0.2)$ & m \\
\hline
\multicolumn{4}{|l|}{\textit{Attitude}}\\
$k_a$ & attitude error & $0.05$ & --- \\
$k_\omega$ & rate error & $0.02$ & (rad/s)$^{-2}$ \\
\hline
\multicolumn{4}{|l|}{\textit{Capture bonus}}\\
$k_b$ & capture bonus & $40.0$ & --- \\
$w_d$ & depth premium & $0.5$ & --- \\
$d_{\mathrm{tol}}$ & capture tolerance & $0.15\rightarrow0.04$ & m \\
$v_{\max}$ & speed gate & $0.10$ & m/s \\
\hline
\multicolumn{4}{|l|}{\textit{Collision penalties}}\\
$C^{\mathrm{target}}$ & target ramp & $2.0$ & --- \\
$C^{\mathrm{inter}}$ & inter-agent ramp & $1.0$ & --- \\
$C_{\mathrm{term}}$ & terminal contact & $20.0$ & --- \\
$r_s-r_h$ & ramp width (both) & $0.10$ & m \\
\hline
\multicolumn{4}{|l|}{\textit{Filter and propellant}}\\
$k_f$ & filter intervention & $0.05$ & --- \\
$w_v$ & translational $\Delta v$ & $1.0$ & (m/s)$^{-1}$ \\
$w_\omega$ & rotational $\Delta v$ & $32.0$ & (rad/s)$^{-1}$ \\
\hline
\end{tabular}
\end{table}

\section{Safety Filter}
\label{sec:safety}
Let $\mathbf{u}^{\mathrm{nom}}_i=\pi_\theta(\mathbf{o}_i)$ be the policy's command.
Independently for each agent, the filter solves the following~\cite{ames_cbf_qp,krasowski_provably_safe_rl}:
\begin{equation}
\begin{aligned}
\mathbf{u}^{\mathrm{safe}}_i=\arg\min_{\mathbf{u}} \quad & \|\mathbf{u}-\mathbf{u}^{\mathrm{nom}}_i\|^{2}\\
\text{s.t.} \quad & C_i\mathbf{u}\leq \mathbf{b}_i,\;\;\|\mathbf{u}\|_\infty\leq\bar{a}.
\end{aligned}
\end{equation}
where $C_i\mathbf{u}\leq\mathbf{b}_i$ encodes the CBF conditions.

\subsection{Inter-Agent Separation}
For each pair $(i,j)$ the separation and the control barrier function are defined: $\Delta\mathbf{p}=\mathbf{r}_i-\mathbf{r}_j$ and
\begin{equation}
h_{ij}=\|\Delta\mathbf{p}\|^{2}-D_s^{2}.
\end{equation}
This CBF requires a HOCBF chain:
\begin{equation}
\psi_0=h_{ij},\quad
\psi_1=\dot{\psi}_0+\lambda_1\psi_0,\quad
\psi_2=\dot{\psi}_1+\lambda_2\psi_1\geq0,
\end{equation}
which leads to the control-affine row~\cite{xiao_belta_hocbf}
\begin{equation}
-2\Delta\mathbf{p}^\top\Delta\mathbf{a}\;\leq\;
2\|\Delta\mathbf{v}\|^{2}+2\Delta\mathbf{p}^\top\mathbf{f}+\lambda_1\dot{h}_{ij}+\lambda_2\psi_1,
\end{equation}
where $\mathbf{f}$ is the CW drift of the relative state. The agents split the separation responsibility equally. Agent $i$ uses only its own acceleration to enforce half of the right-hand side of the row~\cite{wang_safety_barrier_certificates}. If an agent is docked, its teammate takes full responsibility for the pair. When the QP is infeasible, it prioritises the inter-agent rows, dropping the speed-limit row first, followed by the target keep-out row.

\subsection{Approach-Speed Limit}
The speed limit is of relative degree 1, where HOCBF is not needed. The chasers approach the target's $+x$ face and dock on a plane of constant $x$. Therefore, the clearance to the target is simply:
\begin{equation}
s_i=r_{i,x}-\tfrac{1}{2}\big(t_x+l_x\big),
\end{equation}
the axial gap between the chaser and target face. This leads to the CBF~\cite{dunlap_rta_rl},
\begin{equation}
h_v=\nu_0+\nu_1 s_i-\|\mathbf{v}_i\|\;\geq\;0 .
\end{equation}
$\nabla s_i=\hat{\mathbf{e}}_x$ leading to,
\begin{equation}
\hat{\mathbf{v}}_i^\top\mathbf{a}_i\;\leq\;
\nu_1 v_{i,x}-\hat{\mathbf{v}}_i^\top\mathbf{f}_i+\gamma_v h_v .
\end{equation}
where $\mathbf{f}_i$ is the CW drift of agent $i$.

\subsection{Target Keep-Out}

A safe set outside of a box is the complement of a convex set, and therefore, a nonconvex set. Instead, a smooth equation that approximates the whole shape can be used.
\begin{equation}
h_T=\sum_{k\in\{x,y,z\}}\Big(\frac{r_k-c_{T,k}}{\xi_k}\Big)^{m}-1\;\geq\;0 .
\end{equation}

It is enforced with the same HOCBF chain as the inter-agent constraint, with poles $\lambda^{\mathrm{T}}_1$ and $\lambda^{\mathrm{T}}_2$. With $y_k=(r_{i,k}-c_{T,k})/\xi_k$, the gradient and the diagonal Hessian are
\begin{equation}
\frac{\partial h_T}{\partial r_{i,k}}=\frac{m\,y_k^{m-1}}{\xi_k},
\qquad
\frac{\partial^2 h_T}{\partial r_{i,k}^2}=\frac{m(m-1)\,y_k^{m-2}}{\xi_k^2}.
\label{eq:superellipsoid_grad}
\end{equation}
The CBF resulting from this formulation is
\begin{equation}
\begin{split}
-\nabla h_T^\top\mathbf{a}_i\;\leq\;&
\mathbf{v}_i^\top\nabla^2 h_T\,\mathbf{v}_i+\nabla h_T^\top\mathbf{f}_i\\
&+(\lambda^{\mathrm{T}}_1+\lambda^{\mathrm{T}}_2)\,\dot{h}_T+\lambda^{\mathrm{T}}_1\lambda^{\mathrm{T}}_2\,h_T,
\end{split}
\label{eq:superellipsoid_row}
\end{equation}
where $\dot{h}_T=\nabla h_T^\top\mathbf{v}_i$. The agent takes full responsibility for the target keep-out.

This superellipsoid~\cite{barr_superquadrics} provides a single smooth constraint, with a convex unsafe region, that can be tuned in the three
semi-axes with a single exponent to represent any 3D box. At $m=2$, the region is an ellipsoid, evolving into rounded boxes as $m$ grows. However, with finite $m$, a sharp corner cannot be achieved, and the corners of the contact box remain outside the superellipsoid surface.

The CBF guarantees no contact only if the sublevel set contains the whole box. With $\bm{\xi}=\bar{c}+\varepsilon$ and $m=8$, the corner falls in the safe set with $h_T=+0.851$. Thus, the safety filter would not detect a violation to act on, leading to target collisions. Larger $m$ leads to smaller corner gaps and better coverage, but slower docking due to increased CBF intervention for the corner agents.

\subsubsection{Full Enclosure Ablation}

The sum is largest at the corners, so the enclosure is decided there and can be guaranteed by
\begin{equation}
\begin{gathered}
\xi_k=\max\!\Big(\underbrace{\bar{c}_k+\varepsilon}_{\text{clearance}},\;
\underbrace{\bar{c}_k\,3^{1/m}}_{\text{enclosure}}\Big),
\\
\bar{c}=\big[\tfrac{t_x+l_x}{2},\;\tfrac{t_y}{2}+r_b,\;\tfrac{t_z}{2}+r_b\big],
\end{gathered}
\label{eq:rho_cover}
\end{equation}
where $\bar{c}$ are the contact half-extents, $t_x,t_y,t_z$ the target dimensions, $l_x$ the chaser depth along $x$, $r_b$ the chaser bounding-sphere
radius and $\varepsilon$ the clearance. The two arguments achieve different things. The first argument maintains a boundary margin outside the contact regions. The second argument ensures corners are placed on the surface.

\subsection{The Docking-Face Half-Space Keep-Out}
\label{sec:halfspace}
The superellipsoid discussed above is a general approach that can be applied to any 3D box. Therefore, it was chosen to be the keep-out model for the training. However, due to the simple mission geometry, a simpler half-space keep-out zone can be applied. The ports lie on the same plane, and the approach is coaxial, leading to a single plane defining the safe set boundary.

A chaser can only contact the target when $r_x\leq\bar{c}_x$. As $\xi_x=\bar{c}_x+\varepsilon$, the docking-face half-space
\begin{equation}
h_T^{\mathrm{hs}}=r_{i,x}-\xi_x\;\geq\;0,
\qquad \nabla h_T^{\mathrm{hs}}=\hat{\mathbf{e}}_x ,
\label{eq:halfspace}
\end{equation}
is a conservative but exact certificate of non-contact given that attitude error is small, as every state in its safe set is free of contact. The CBF resulting from this formulation is simply
\begin{equation}
-a_{i,x}\;\leq\;f_{i,x}+(\lambda^{\mathrm{T}}_1+\lambda^{\mathrm{T}}_2)\,v_{i,x}+\lambda^{\mathrm{T}}_1\lambda^{\mathrm{T}}_2\,(r_{i,x}-\xi_x),
\label{eq:halfspace_row}
\end{equation}
where $f_{i,x}=3n^2x+2n\dot{y}$ is the $x$ component of $\mathbf{f}_i$.

\subsection{Angular Rate Limit}
The angular rate limit can be achieved with a standard CBF of the form:
\begin{equation}
h_\omega=\omega_{\max}^{2}-\|\boldsymbol{\omega}_i\|^{2}\geq0
\;\Rightarrow\;
2\boldsymbol{\omega}_i^\top\boldsymbol{\alpha}_i\leq \gamma_\omega\,h_\omega ,
\end{equation}
where $\omega_{\max}$ is set to be equal to the capture gate angular speed. This ensures the angular-speed requirement is satisfied by construction at sampling instants under a perfect-sensing assumption.

\section{Experimental Set-Up}
\label{sec:setup}

The dynamics and kinematics are simulated by a custom vectorised 6-DOF environment, integrated with an explicit Euler method. The environment is integrated with BenchMARL~\cite{benchmarl}, which contains the MAPPO implementation discussed earlier.

\begin{table}[htbp]
\centering
\caption{\textbf{Scenario geometry.}}
\label{tab:geometry}
\tablestyle
\begin{tabular}{|l|l|}
\hline
\textbf{Quantity} & \textbf{Value} \\
\hline\hline
Chasers $N$ & $9$ \\
Chaser body (6U CubeSat) & $0.100\times0.2263\times0.366$\,m \\
Target body & $2.0\times2.4263\times2.4263$\,m \\
Port grid & $3\times3$ on the $+x$ face \\
Port pitch & $1.10$\,m \\
Berth stand-off from face & $0.20$\,m \\
Berth position & $x=1.25$\,m \\
\hline
\end{tabular}
\end{table}

Table~\ref{tab:geometry} displays the key geometrical parameters. The target body size is chosen to accommodate the 9 agents with $1.10$\,m spacing. The berth stand-off from the face emulates a capturing mechanism away from the target face.

\begin{table}[htbp]
\centering
\caption{\textbf{Initial conditions and episode parameters.}}
\label{tab:initcond}
\tablestyle
\begin{tabular}{|l|l|}
\hline
\textbf{Quantity} & \textbf{Value} \\
\hline\hline
Spawn box centre & $[10,\,0,\,0]$\,m \\
Spawn box half-extent & $[1.5,\,3.0,\,3.0]$\,m \\
Minimum spawn separation & $0.9$\,m \\
Initial attitude & uniform $\leq0.785$\,rad, random axis \\
Initial body rates & $\mathbf{0}$ \\
Episode horizon & $300$ steps \\
Control step & $1.0$\,s ($10$ dynamics substeps) \\
Mean motion $n$   & $7.33\times10^{-5}$\,rad/s \\
Orbit radius $R_{\mathrm{orb}}$  & $42{,}000$\,km (GEO) \\
Thrust authority $\bar{a}$ & $0.005$\,m/s$^2$ \\
Angular authority & $0.02$\,rad/s$^2$ \\
\hline
\end{tabular}
\end{table}

Table~\ref{tab:initcond} displays the initial conditions of the setup. The spawn box is large to expose the agents to a large range of starting conditions where they may have to travel the extent of the spawn box in the $y$--$z$ plane to approach their target port. This setup later becomes the limiting factor in the swarm size. The episode horizon is set to be large to give the agents plenty of time to discover docking. A control step of $1.0$\,s is chosen to be in line with the low compute requirements of a small satellite, with dynamics substeps giving accuracy in the physics simulation. A geostationary orbit (GEO) is chosen as it is a common orbit for on-orbit servicing~\cite{pyrak_mev_geo}. Finally, the actuator limits are set to be representative of satellites of this size~\cite{nasa_soa_2026}.

\begin{table}[htbp]
\centering
\caption{\textbf{Network hyperparameters.}}
\label{tab:hyper}
\tablestyle
\begin{tabular}{|l|l|}
\hline
\textbf{Hyperparameter} & \textbf{Value} \\
\hline\hline
Actor / critic network & $256\times256$ MLP, $\tanh$ \\
Actor parameters & shared across agents \\
Critic & centralised \\
Discount $\gamma$ & $0.99$ \\
GAE $\lambda_{\mathrm{GAE}}$ & $0.95$ \\
Clip $\epsilon$ & $0.2$ \\
Entropy coefficient & $0.01$ \\
Critic coefficient & $1.0$ \\
Learning rate & $3\times10^{-4}$ \\
Parallel environments & $32$ \\
Frames per batch & $19{,}200$ \\
Minibatch size & $4096$ \\
Epochs per batch & $4$ \\
Total frames & $25\times10^{6}$ \\
\hline
\end{tabular}
\end{table}

The actor and critic are multilayer perceptrons (MLPs). The hyperparameters displayed in Table~\ref{tab:hyper} were initially based on previous research and later refined~\cite{andrychowicz_what_matters}.

\begin{table}[htbp]
\centering
\caption{\textbf{Capture-gate and exploration curriculum.}}
\label{tab:curriculum}
\tablestyle
\begin{tabularx}{\columnwidth}{|l|>{\raggedright\arraybackslash}X|}
\hline
\textbf{Schedule} & \textbf{Value} \\
\hline\hline
Position gate & $0.15\rightarrow0.04$\,m \\
Attitude gate & $0.175\rightarrow0.0349$\,rad \\
Steps & $11$ \\
Advancement criterion & $2$ consecutive greedy evals of $\geq95\%$ per-agent capture\\
Dwell between steps & $8$ batches \\
Capture shaping radius & $\max(4\,d_{\mathrm{tol}},\,0.2)$\,m \\
Policy-noise ceiling & $1.0\rightarrow0.15$ \\
Policy-noise floor & $0.1$ \\
\hline
\end{tabularx}
\end{table}

As Table~\ref{tab:curriculum} shows, attitude and position gates tighten together. The curriculum helps the agents discover the tight docking requirements more quickly. A key design is the clamping of the policy noise. As discussed earlier, the noise floor ensures the policy always retains some exploration. On the other hand, the tightening ceiling reduces exploration late in training, enabling the sharpening of the policy. The ceiling is lowered linearly from $1.0$ to $0.15$ between $50\%$ and $90\%$ of the training frames.

\begin{table}[htbp]
\centering
\caption{\textbf{Safety-filter parameters.}}
\label{tab:cbf_params}
\tablestyle
\begin{tabular}{|l|c|c|}
\hline
\textbf{Parameter} & \textbf{Value} & \textbf{Units} \\
\hline\hline
\multicolumn{3}{|l|}{\textit{Inter-agent keep-out}} \\
Keep-out radius $D_s$                       & $0.55$  & m \\
Chain poles $\lambda_1,\lambda_2$ & $0.10,\;0.15$ & s$^{-1}$ \\
Responsibility radius $R_{\mathrm{act}}$    & $\infty$ & m \\
\hline
\multicolumn{3}{|l|}{\textit{Target keep-out (as trained)}} \\
Geometry                                     & superellipsoid, $m=8$ & --- \\
Clearance                                    & $0.08$ & m \\
Semi-axes $\xi_{x,y,z}$                     & $1.130,\,1.514,\,1.514$ & m \\
Chain poles $\lambda^{\mathrm{T}}_1,\lambda^{\mathrm{T}}_2$ & $0.15,\;0.15$ & s$^{-1}$ \\
\hline
\multicolumn{3}{|l|}{\textit{Speed and rate limits}} \\
Speed limit $\|\mathbf{v}\|\le\nu_0+\nu_1 s$ & $0.13 + 0.012\,s$ & m/s \\
Speed-limit gain $\gamma_v$ & $0.5$  & s$^{-1}$ \\
Max angular rate $\omega_{\max}$             & $0.05$ & rad/s \\
Angular-rate gain $\gamma_\omega$ & $0.1$  & s$^{-1}$ \\
\hline
\multicolumn{3}{|l|}{\textit{Control bounds and timing}} \\
Linear authority $\bar{a}$                   & $0.005$ & m/s$^2$ \\
Angular authority                            & $0.02$  & rad/s$^2$ \\
Control interval $\Delta t$                  & $1.0$   & s \\
\hline
\end{tabular}
\end{table}

Finally, Table~\ref{tab:cbf_params} summarises the filter parameters. $R_{\mathrm{act}}$ is the radius within which neighbours are included in the filter. It is set to infinity so that every pair is constrained.

\section{Results}
\label{sec:results}

\subsection{Training Behaviour}
\label{sec:training}
\begin{figure}[t]
\centering %
\includegraphics[width=\linewidth]{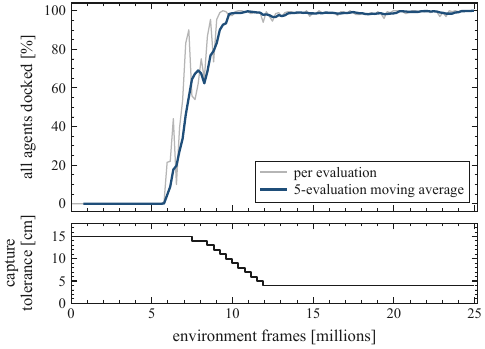}
\caption{Training progress.}
\label{fig:training}
\end{figure}
Figure~\ref{fig:training} shows the training progress of the baseline run. The all-agents-docked rate is derived from a 200-episode evaluation. Each tightening produces a transient drop in success, which is more pronounced in the earlier, less stringent gates. The final gate is reached at 11.7 million frames, after which the policy makes minor gains in success.

\subsection{Monte Carlo Baseline}
Following training, a Monte Carlo study of a total of $5000$ episodes pooled from the 5 training seeds' best checkpoints was performed, with results in Table~\ref{tab:mc_baseline}.

\begin{table}[htbp]
\centering
\caption{\textbf{Monte Carlo results averaged over the five training seeds, with the half-space keep-out, exact actuation and the safety filter
reading the noisy sensors.}}
\label{tab:mc_baseline}
\tablestyle
\begin{tabular}{|l|c|}
\hline
\textbf{Metric} & \textbf{Value} \\
\hline\hline
All agents docked, no collision & $99.54\%$ \\
Failed -- collision & $0.00\%$ \\
Failed -- timeout & $0.46\%$ \\
Per-agent capture rate & $99.92\%$ \\
Episodes with any inter-agent contact & ${0.00\%}$ (0/5000) \\
Episodes with any target contact & ${0.00\%}$ (0/5000) \\
Mean linear $\Delta v$ per agent & $0.345$\,m/s \\
Mean angular $\Delta v$ per agent & $0.172$\,rad/s \\
Mean episode length & $188.0$ steps \\
Hard-infeasible QP (episodes) & $5.2\%$ \\
\hline
\end{tabular}
\end{table}

For the baseline policy, the half-space keep-out was chosen as it achieves the safety requirements while being simple. However, the effect of the different keep-outs will be discussed later.

\begin{figure}[t]
\centering
\includegraphics[width=\linewidth]{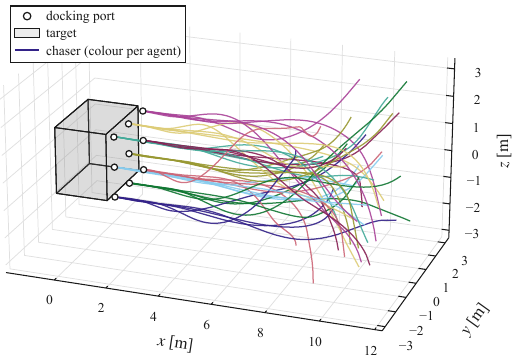}
\caption{Docking trajectories for five Monte Carlo episodes, coloured by agent.}
\label{fig:trajectories}
\end{figure}
Figure~\ref{fig:trajectories} visualises the 3D trajectories where the 9 agents converge on their respective ports. The trajectories are coloured by agent, where each agent has a fixed port across the visualised episodes.

\begin{figure}[t]
\centering
\includegraphics[width=\linewidth]{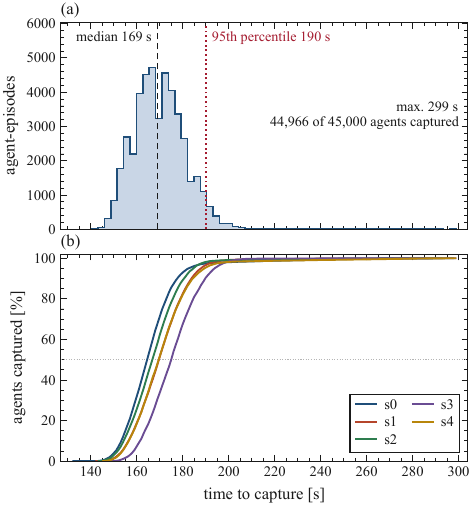}
\caption{Distribution of time to capture during the Monte Carlo evaluation. (a)~Pooled distribution. (b)~The per-seed cumulative distribution.}
\label{fig:timetodock}
\end{figure}

As shown in Table~\ref{tab:mc_baseline}, the final policy was over $99\%$ successful and importantly safe. Not a single collision was registered. QP infeasibilities occurred in $5.2\%$ of the episodes. However, the margin included in the CBFs prevented the infeasible cases from resulting in a collision. Furthermore, the choice of the 300-step horizon is justified by Fig.~\ref{fig:timetodock} where the median time to capture was $169$\,s and $99.54\%$ of the episodes reached complete success within the horizon. Figure~\ref{fig:timetodock} also highlights the similarity between the seeds, suggesting that the time-to-dock is a characteristic of the method rather than a particular run.

\subsection{Safety Envelope}

\begin{figure}[t]
\centering
\includegraphics[width=\linewidth]{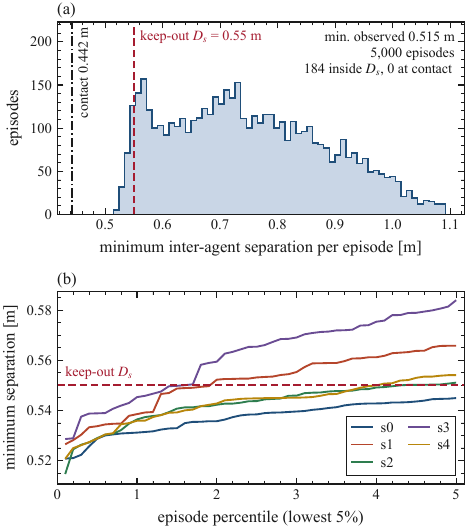}
\caption{Minimum inter-agent separation per episode over the Monte Carlo.
(a)~Pooled distribution.
(b)~The lowest $5\%$ of episodes for each seed.}
\label{fig:separation}
\end{figure}

The inter-agent keep-out radius was set to be $0.55$\,m compared to a contact radius of $0.442$\,m. This margin was provided to counter the uncertainties in the relative sensing and actuators, as well as the infrequent control step.
Across the Monte Carlo evaluation, the smallest inter-agent distance recorded was $0.515$\,m, well away from the contact distance, while $96.32\%$ of the episodes adhered to the $0.55$\,m keep-out. Figure~\ref{fig:separation} displays this distribution and highlights the importance of buffers in the presence of actuator and sensing uncertainties. That being said, Gaussian uncertainties are unbounded, and a CBF filter cannot provide an absolute guarantee under them. In this figure, the seed discrepancy is displayed where seed 0 is below the keep-out radius as early as the 5th percentile, but seed 3 maintains this distance beyond the 2nd percentile. Due to the variability in seeds, the keep-out margin should be chosen carefully.

\begin{figure}[t]
\centering
\includegraphics[width=\linewidth]{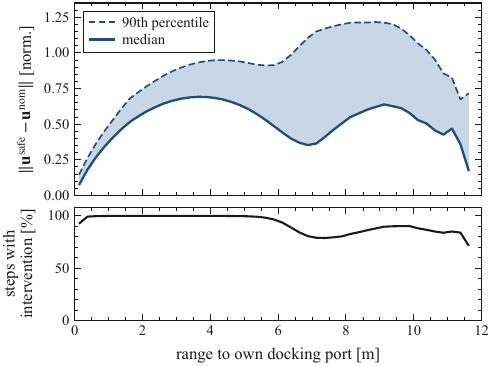}
\caption{Filter intervention as a function of range to the agent's own port across the $5000$ Monte Carlo episodes.}
\label{fig:intervention}
\end{figure}

The frequency and the magnitude of the filter intervention vary with the distance of the agents to their own docking port, and Fig.~\ref{fig:intervention} shows this evolution. The largest interventions occur at $\approx7.5$--$10$\,m, as shown by the 90th percentile line. This is the part of the approach, where agents are most at risk of collisions and cross paths. The filter is active in almost every step between $1$ and $5$\,m. In the final metre, the correction magnitude falls. However, the filter still acts in $92\%$ of the steps within $0.25$\,m of the port. This further supports the finding in Table~\ref{tab:cbf_eval} that the policy relies on the filter.

\subsection{Effect of the Safety Filter}
To better understand the effect of the safety filter, ablations are performed where seed 3 is trained without the filter. The remaining configuration is unaltered. Both policies are evaluated with and without the filter, and the results are summarised in Table~\ref{tab:cbf_eval}.

\begin{table}[htbp]
\centering
\caption{\textbf{Safety-filter ablation for seed 3 with identical network configurations.}}
\label{tab:cbf_eval}
\tablestyle
\begin{tabular}{|l|c|c|c|c|}
\hline
\textbf{Trained} & \multicolumn{2}{c|}{\textbf{With filter}} & \multicolumn{2}{c|}{\textbf{Without filter}} \\
\cline{2-5}
\textbf{Evaluated} & \textbf{On} & \textbf{Off} & \textbf{Off} & \textbf{On} \\
\hline\hline
Complete success     & $\mathbf{100.00\%}$ & $0.00\%$  & $0.00\%$  & $0.10\%$ \\
Per-agent capture    & $100.00\%$          & $0.00\%$  & $2.58\%$  & $18.84\%$ \\
Inter-agent contact  & $\mathbf{0.00\%}$   & $79.10\%$ & $79.90\%$ & $\mathbf{0.00\%}$ \\
Target contact       & $\mathbf{0.00\%}$   & $20.90\%$ & $13.50\%$ & $0.90\%$ \\
Timeout              & $0.00\%$            & $0.00\%$  & $6.60\%$  & $99.00\%$ \\
Linear $\Delta v$    & $0.344$             & $0.179$   & $0.195$   & $0.318$ \\
\hline
Seeds / episodes     & $1$ / $1000$ & $1$ / $1000$ & $1$ / $1000$ & $1$ / $1000$ \\
\hline
\end{tabular}
\end{table}

When the baseline policy trained with the filter was evaluated without it, no docking success was reported. The RL policy has become dependent on the filter, similar to past research~\cite{hamilton_rta_ablation}. This was despite the filter intervention penalty included in the reward to prevent this dependence.

When the policy was trained without the filter, it was not able to get past the first curriculum gate. Therefore, the filter is not only required for safety, but for learning to occur at all. This does not prove that the task could not be learned with different configurations, but it suggests a CBF filter can help learning by maintaining the actions in the safe set. Therefore, it may be possible that a CBF filter can enable some tasks where learning would not have been possible otherwise.

Evaluating the unfiltered policy with the filter resulted in no inter-agent collisions and a single complete success. Although $18.84\%$ of the agents docked, $99.0\%$ of the episodes timed out due to the policy not having learned to work with the filter. The small number of target collisions occurred in the cases of QP infeasibility, where inter-agent collision avoidance is prioritised by the filter.

The reverse question is whether the safety filter alone is sufficient. Table~\ref{tab:lqr_cbf} summarises the results of this investigation. The nominal linear-quadratic regulator (LQR) controller evaluated without the filter resulted in collisions in every episode. The same nominal controller was evaluated with the filter to isolate the effect of the filter. This removed all inter-agent collisions, but still, no success was observed, as the fleet deadlocked, leading to timeouts in $98.9\%$ of the runs. QP infeasibility was recorded at $10.0\%$ compared to $5.2\%$ for the learned policy. Therefore, the safety filter improves the LQR controller's safety but does not make it performant. The learned policy is both and is required to coordinate the multi-agent docking.

\begin{table}[htbp]
\centering
\caption{\textbf{Learned policy against an LQR nominal controller through the identical safety filter, with $1000$ episodes for the LQR evaluation.}}
\label{tab:lqr_cbf}
\tablestyle
\begin{tabular}{|l|c|c|c|c|c|}
\hline
\textbf{Nominal} & \textbf{Filter} & \textbf{Success} & \textbf{Inter-agent} & \textbf{Target} & \textbf{Timeout} \\
\hline\hline
LQR & off & $0.00\%$           & $93.20\%$          & $6.80\%$          & $0.00\%$  \\
LQR & on  & $0.00\%$           & $\mathbf{0.00\%}$  & $1.10\%$          & $98.90\%$ \\
RL  & on  & $\mathbf{99.54\%}$ & $\mathbf{0.00\%}$  & $\mathbf{0.00\%}$ & $0.46\%$  \\
\hline
\end{tabular}
\end{table}

\subsection{Fuel}
The linear and angular $\Delta v$ were compared to a collision-agnostic LQR baseline, as shown in Table~\ref{tab:fuel}. The LQR reference is evaluated at the same $4$\,cm and $2^\circ$ capture gate with ideal state knowledge. It also uses the same Clohessy--Wiltshire plant, time step and actuator limits, with the filter and collisions disabled. The translational controller is an infinite-horizon discrete LQR with weights set by Bryson's rule from the capture tolerances and the acceleration bound~\cite{bryson1975applied}. The attitude is controlled by a quaternion PD law~\cite{wie_quaternion_feedback}. The baseline simply provides a bound that would not be achievable when avoiding collisions but is a useful benchmark nonetheless. The $127\%$ increase is expected. However, the large angular $\Delta v$ points to a poorly tuned angular fuel cost. Given that attitude control was not coupled with the linear actuation, a simple LQR could have achieved better results. Nonetheless, we maintain the current 6-DOF approach as it better generalises to cases where attitude and linear actuation could be coupled.

\begin{table}[htbp]
\centering
\caption{\textbf{Fuel use against a collision-agnostic LQR reference.}}
\label{tab:fuel}
\tablestyle
\begin{tabular}{|l|c|c|c|}
\hline
 & \textbf{RL + filter} & \textbf{LQR ref.} & \textbf{Change} \\
\hline\hline
Linear $\Delta v$ per agent   & $0.3446$\,m/s   & $0.1520$\,m/s   & $+127\%$ \\
Angular $\Delta v$ per agent  & $0.1716$\,rad/s & $0.0460$\,rad/s & $+273\%$ \\
\hline
\end{tabular}
\end{table}

\subsection{Seed Replicability}
The training was performed with five training seeds with the exact same configurations to investigate seed replicability~\cite{agarwal_deep_rl_precipice}. Each policy was evaluated on the same fixed evaluation seed so the episode distribution is common and the observed spread is due to training only. For each seed, the checkpoint was chosen by the highest three-point moving average of success. This was scored on a screening episode set. The reported results were obtained from a different set of episodes to avoid selection bias from influencing the results.

\begin{figure}[t]
\centering
\includegraphics[width=\linewidth]{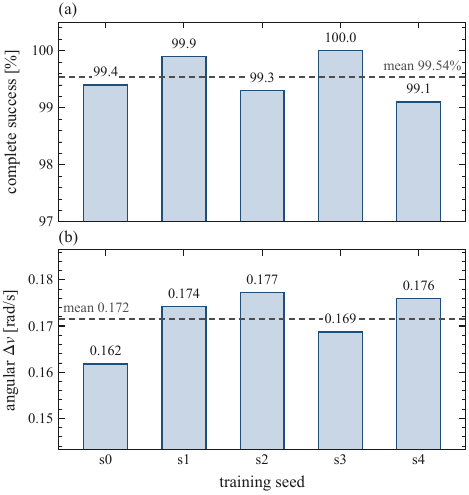}
\caption{Per-seed outcome over five training seeds. (a)~Complete success.
(b)~Angular $\Delta v$.}
\label{fig:seeds}
\end{figure}

All five seeds converged to the final capture gate. Figure~\ref{fig:seeds} summarises the results in success and fuel consumption. Although all seeds achieved similar success, angular fuel consumption varied more than the linear fuel consumption, further indicating poor fuel tuning. However, the spread of the linear fuel was low, like the complete successes, with a coefficient of variation of $1\%$. This suggests all the seeds discovered similar docking patterns.

\subsection{Keep-Out Geometry}
\label{sec:keepout_geom}

The filter's target keep-out is changed during evaluation with no retraining. The results in Table~\ref{tab:keepout_geom} are from the same policies trained in Section~\ref{sec:training} with the $m=8$ superellipsoid. Therefore, the differences in the results are purely due to the runtime safety filter changes. 

The half-space keep-out is exact by construction, and the $m=16$ superellipsoid with the full enclosure is safe by argument, since it ensures the corners are contained. This is confirmed by the evaluation. Although corner leaks leading to target collisions with $m=8$ were observed in all seeds, with the two corrections the leak problem disappears and both these evaluations record no collisions.

Both ablations result in an increase in the time to dock. This is particularly significant for the $m=16$ case and is due to the smaller margin between the keep-out surface and the off-centre ports in the ablations, as the flatter surfaces sit closer to them. This results in a more aggressive correction by the safety filter and a slower final approach. 

It is also worth stating that the CBF poles are not interchangeable, as the growth rates of the superellipsoid and the half-space are not the same. The same poles would lead to different filter aggressiveness. Thus, the half-space is evaluated with $\lambda^{\mathrm{T}}_1=\lambda^{\mathrm{T}}_2=0.04$\,s$^{-1}$, against $0.15$\,s$^{-1}$ for the superellipsoid.

The effect of the episode horizon on the timeout is also investigated. Longer episodes allow more agents to dock, but given the small number of timeouts, episode length is not the driving factor.

\begin{table}[htbp]
\centering
\caption{\textbf{The five seed policies
evaluated under varying target keep-out geometry and episode horizon over the $5000$-episode Monte Carlo.}}
\label{tab:keepout_geom}
\tablestyle
\begin{tabular}{|l|c|c|c|c|c|}
\hline
\textbf{Keep-out} & \textbf{Horizon} & \textbf{Success} & \textbf{Target} & \textbf{Timeout} & \textbf{Steps} \\
\hline\hline
\multirow{2}{*}{$m=8$}      & $300$ & $99.12\%$           & $13$         & $31$ & $\mathbf{170}$ \\
                            & $600$ & $99.44\%$           & $15$         & $13$ & $171$ \\
\hline
\multirow{2}{*}{$m=16$}     & $300$ & $99.58\%$           & $\mathbf{0}$ & $21$ & $268$ \\
                            & $600$ & $\mathbf{99.98\%}$  & $\mathbf{0}$ & $1$  & $268$ \\
\hline
\multirow{2}{*}{half-space} & $300$ & $99.54\%$           & $\mathbf{0}$ & $23$ & $188$ \\
                            & $600$ & $99.84\%$           & $\mathbf{0}$ & $8$  & $189$ \\
\hline
\end{tabular}
\end{table}

Despite the success of the half-space keep-out during evaluation, training under the half-space at $\lambda^{\mathrm{T}}=0.04$ does not get past the $0.110$\,m gate. During this training, no collisions are observed, and all the failures are timeouts. This occurs as the filter engages more for a half-space keep-out as it is active over a greater range. This keeps evaluation safe but suggests that the training and evaluation CBFs may be chosen to have different aggressiveness.

\subsection{Robustness to Actuator Uncertainty}
The agents were only exposed to exact actuation during training. The five seed policies with the half-space keep-out were evaluated with exact actuation and the two uncertainty levels of Table~\ref{tab:actuator_model}, and the results are summarised in Table~\ref{tab:actuator}. 

In the high case, a single inter-agent collision was observed. Therefore, the margin in the target and inter-agent keep-out rows was sufficient for the typical actuator uncertainty but fell short in the high actuation case given the number of evaluation episodes.

Beyond the total success indicator, the inter-agent approach margin data supports the same conclusion. The distribution of closest inter-agent approaches remains unchanged across the three conditions as far as the current number of evaluations can resolve. Therefore, an actuator error of this magnitude and distribution has a negligible effect other than at the tail end of the distribution where it can lead to rare but large errors causing collisions.

\begin{table}[htbp]
\centering
\caption{\textbf{The five seed policies
evaluated under the actuation model over the $5000$-episode Monte Carlo.}}
\label{tab:actuator}
\tablestyle
\begin{tabular}{|l|c|c|c|c|}
\hline
\textbf{Actuation} & \textbf{Success} & \textbf{Target} & \textbf{Inter-agent} & \textbf{QP infeas.} \\
\hline\hline
exact   & $\mathbf{99.54\%}$  & $\mathbf{0}$ & $\mathbf{0}$ & $5.16\%$ \\
typical & $99.40\%$           & $\mathbf{0}$ & $\mathbf{0}$ & $5.34\%$ \\
high    & $99.36\%$           & $\mathbf{0}$ & $1$          & $5.64\%$ \\
\hline
\end{tabular}
\end{table}

\subsection{Scalability}
\label{sec:scalability}
The same five policies trained with nine agents were used to evaluate different numbers of agents. The results are shown in Table~\ref{tab:scaling}. The spawn box and target grid sizes were regenerated for the different numbers of agents to match the $N=9$ case in their spawn and target port separation. 

The policy was similarly successful for a smaller number of agents. However, the total success dropped with the larger number of agents, equaling $85.9\%$ for 20 agents. 

This failure is not attributed to the policy. Complete success requires all $N$ agents to dock, meaning for $N=20$ a per-agent capture of $97.48\%$ would give $0.9748^{20} = 60\%$ if the losses were independent. This is lower than the measured $85.9\%$, suggesting the failures occur on concentrated cases with particularly congested starts rather than distributed evenly.

The effect of this congestion is better reflected by the QP infeasibility percentages. These grow rapidly past nine agents, and contact first occurs at $N=12$ and grows with the swarm size. As the fleet increases in size, the problem becomes overconstrained, and the QP rows become infeasible, leading to collisions and timeouts. Therefore, the filter saturating limits the fleet size and not the policy failing to dock.

\begin{table}[htbp]
\centering
\caption{\textbf{The five seed policies
evaluated for different fleet sizes over the $5000$-episode Monte Carlo.}}
\label{tab:scaling}
\tablestyle
\begin{tabular}{|c|c|c|c|c|c|}
\hline
$\boldsymbol{N}$ & \textbf{Success} & \textbf{Per-agent} & \textbf{Target} & \textbf{Inter-agent} & \textbf{QP infeas.} \\
\hline\hline
$4$  & $99.9\%$  & $99.99\%$  & $0.00\%$ & $0.00\%$ & $0.00\%$  \\
$6$  & $99.9\%$  & $99.98\%$  & $0.00\%$ & $0.00\%$ & $0.64\%$  \\
$9$  & $99.5\%$  & $99.92\%$  & $0.00\%$ & $0.00\%$ & $5.16\%$  \\
$12$ & $98.2\%$  & $99.74\%$  & $0.04\%$ & $0.00\%$ & $18.70\%$ \\
$16$ & $94.3\%$  & $99.10\%$  & $0.46\%$ & $0.04\%$ & $46.86\%$ \\
$20$ & $85.9\%$  & $97.48\%$  & $1.34\%$ & $0.24\%$ & $69.80\%$ \\
\hline
\end{tabular}
\end{table}

\subsection{Computational Cost}
\label{sec:compute}

The deployment cost of the policy is reported as arithmetic and memory costs rather than wall-clock time, as measured timings are dependent on the device. However, memory and floating-point counts are machine-independent. Table~\ref{tab:compute} displays the cost per control step of the deployed policy, including the filter.

Each policy step requires approximately $340$\,kFLOP normally when the filter solves a single QP, and $690$\,kFLOP in the worst case. The worst case is when the QP infeasibility forces the dropping of the velocity and then the target rows leading to three QP solves. At the policy rate of $1$\,Hz, this equals $0.34$ and $0.69$\,MFLOP/s respectively. Even in the worst case, this is over an order of magnitude below a single core of the rad-hard LEON4-based GR740, which achieves $22.7$\,MFLOP/s on the Linpack benchmark~\cite{gr740_benchmark}. This is also more than three orders of magnitude below the RAD5545 at over $3.7$\,GFLOP/s~\cite{berger_rad5545}. CubeSats commonly use lower-cost on-board computers based on ARM Cortex-M microcontrollers or LEON3FT processors~\cite{nasa_soa_2026}, where the margin would be smaller.

The storage may be the more constrained resource. The network
requires $296$\,KiB of flash for its weights at single precision. This is trivial for a rad-hard flight processor but could be a significant allocation for a CubeSat class OBC~\cite{nasa_soa_2026}. Post-training quantisation of the weights to int8~\cite{jacob_quantization} using per-output channel symmetric scaling~\cite{krishnamoorthi_quantization} can reduce this to a more manageable $74$\,KiB. Evaluating the policy with the quantised weights results in no measurable change in policy success. For the seed 3 policy, complete success remains $100\%$ and linear $\Delta v$ is the same to three significant figures.

\begin{table}[htbp]
\centering
\caption{\textbf{Cost of the controller.}}
\label{tab:compute}
\tablestyle
\begin{tabular}{|l|c|}
\hline
\textbf{Quantity} & \textbf{Value} \\
\hline\hline
Control period                        & $1.0$\,s \\
Policy parameters                     & $75{,}788$ ($296$\,KiB, fp32) \\
Policy arithmetic                     & $152$\,kFLOP \\
QP size                               & $3$ variables, $10$ rows $+$ $6$ bounds \\
Active sets per solve                 & $696$ \\
QP solves (worst case)                & $3$ \\
Filter arithmetic (normal / worst)    & ${\sim}185$ / ${\sim}535$\,kFLOP \\
\hline
\textbf{Total (normal / worst)}       & ${\sim}340$ / ${\sim}690$\,kFLOP \\
\textbf{Sustained rate}               & $0.34$ / $0.69$\,MFLOP/s \\
\hline
\end{tabular}
\end{table}

\section{Discussion}
\label{sec:discussion}
The safety results are not certified but rather empirical. In the $5000$-episode Monte Carlo study, no inter-agent or target contacts were observed. This bounds the contact rate below approximately $0.06\%$ at $95\%$ confidence~\cite{hanley_rule_of_three}. However, the QP was infeasible in $5.2\%$ of the episodes. Therefore, in these episodes the forward invariance cannot be guaranteed as the constraints cannot all be met. In addition, the filter acts on the noisy measurements and the plant executes an uncertain command. The uncertainties in both the sensing and the actuation weaken the certificate on top of the discrete sampling. This is shown by the minimum inter-agent separation of $0.515$\,m, below $D_s=0.55$\,m under exact actuation, and the single inter-agent collision under the high-actuation case. Consequently, the absence of contacts in the baseline is due to the margin and not just the certificate. To summarise, because sensing and actuation uncertainties are unbounded, the system can only be probabilistically safe~\cite {cosner_stochastic_dtcbf}.

The safety can be given a probabilistic interpretation and should be estimated given the inter-agent collision observed in the high-actuation uncertainty run. First, the navigation error's effect is considered to derive a conservative estimate of the per-step probability of inter-agent collisions. The keep-out $D_s$ is viewed as the contact distance plus a buffer against navigation uncertainties as in the probabilistic safety barrier certificates of Luo et al.~\cite{luo_prsbc}. The filter is designed to keep the estimated inter-agent separation at or above $D_s$. If the filter is holding a pair at $D_s$ given the estimated separation, a contact will occur if the relative position error along the line of sight exceeds $D_s-r_c-\delta$. $\delta=2.5$\,mm, and is how far the separation can reduce between the $1$\,s control steps. The sensing uncertainties in Table~\ref{tab:sensing} are Gaussian. Therefore, the per-step probability of contact per pair is conservatively approximated by:
\begin{gather}
P\big(\|\Delta\mathbf{p}\|<r_c\big)\leq\Phi\!\Big(-\frac{D_s-r_c-\delta}{\sigma_{ij}}\Big),
\label{eq:prob_step}\\
\sigma_{ij}^2=s_i^2+s_j^2,\quad s_k^2=\sigma_b^2+(\sigma^0+\kappa\rho_k)^2,
\nonumber
\end{gather}
where $\Phi(\cdot)$ is the standard normal cumulative distribution function, and $\rho_k$ is the range of agent $k$ to its port. The filter is provided with the sensing of each agent relative to their port requiring the addition of the pair's navigation uncertainties. The largest distance of $11.8$\,m is the bounding case with $\sigma_{ij}=22.7$\,mm. Therefore, the buffer is $4.65\sigma_{ij}$, which conservatively estimates the contact probability at $1.6\times10^{-6}$ per pair and step. Alternatively, this approach can be framed as a design variable. A target probability $\epsilon$ determines the keep-out required as $D_s=r_c+\delta+z_{1-\epsilon}\,\sigma_{ij}$, where $z$ is the standard normal quantile. This bound depends only on the sensing model and the filter. Thus, it can be evaluated before the simulation.

The bound can be expanded to include the actuation errors. If a pair were braking along the line of sight with a relative deceleration of magnitude $a_{\mathrm{rel}}$ and a thrust error $e$, the pair would receive an acceleration error of $e\,a_{\mathrm{rel}}$. Under the HOCBF chain, a constant acceleration error produces a steady-state separation offset of $e\,a_{\mathrm{rel}}/(\lambda_1\lambda_2)$. Assuming both agents brake at full thrust, the resulting worst-case $1\sigma$ offset, denoted $\sigma_a$, is $13.8$\,mm for the typical case and $55.1$\,mm for the high case.

$\sigma_{ij}$ in~\eqref{eq:prob_step} is replaced by $\sqrt{\sigma_{ij}^2+\sigma_a^2}$ leading to the buffer to reduce to $4.0\sigma$ for the typical case and to $1.8\sigma$ for the high case. These correspond to per step probability bounds of $3.5\times10^{-5}$ and $4.0\times10^{-2}$. The large increase in the estimate for the high actuation uncertainty case is in line with the first observed inter-agent collision occurring for this condition.

An attempt can  be made to relate the probabilities to the empirical data from the Monte Carlo evaluations. The closest approach of every pair in the Monte Carlo study is recorded. These dominate the total risk. Each pair's constant bias is included in their pairwise closest approach. Thus, these biases are removed giving an unbiased list of closest approaches where the bias uncertainty can be readded by the following analysis. The uncertainty is transmitted through the sensing noise and the actuation overshoot as calculated in the new $\sigma_{ij}$ giving $23$\,mm for the typical case and $58$\,mm for the high case at the closest pair. Summing the probability of violating the collision radius given the  closest approach distance and $\sigma_{ij}$ over every pair and dividing by the $5000$ episodes results in an approximate upper-bound for a per episode inter-agent contact probability. This is $1.2\times10^{-5}$ for the typical case and $4.4\times10^{-3}$ for the high case. This corresponds to approximate upper bounds of $0.06$ and $22$ expected inter-agent contacts over $5000$ episodes. The estimate is conservative by roughly an order of magnitude for the high case.

The above estimations are only approximate and hold only while the filter keeps the estimated separation at $D_s$. Additionally, it does not cover QP infeasibility or vision dropouts.

The ablations show that the filter is required for the training to occur at all as well as for safety. The policy that was trained without the filter could not pass the first curriculum gate due to the congested approach leading to many collisions. This does not prove that this task could not be learned without a filter, but shows that the filter can help learn a task. Additionally, the policy trained with the filter was found to be dependent on it and achieved no success due to frequent collisions when operated without the filter. The policy not having learned to avoid collisions by itself is acceptable if the filter is always present. However, this conclusion results in the filter becoming a flight-critical part of the policy~\cite{hobbs_rta}.

However, the choice of the filter during runtime versus training remains a design choice. A policy trained with the $m=8$ superellipsoid achieved $>99.5\%$ success rate when evaluated with the half-space keep-out. However, training with half-space keep-out never got past the $0.110$\,m gate due to the filter engaging at a greater distance. Consequently, a policy can be trained with a less intrusive filter to help learning, but not necessarily with the filter of deployment that may be chosen to be stricter. 

The policy observes only its two nearest neighbours, whereas the filter uses the state of every agent. In a larger swarm, the number of agents that can constrain one chaser is set by the local density and not the fleet size. However, the scalability study shows that the density is the limiting factor. The QP infeasibility grows from $5.2\%$ at $N=9$ to $69.8\%$ at $N=20$. Contacts first appear at $N=12$, while the per-agent capture stays above $97\%$ at $N=20$. Therefore, the fleet size is limited by the feasibility of the filter in the congested phase and not by the policy. Assigning ports to reduce crossing paths or staggering the arrivals could reduce this congestion.

The final docking precision is limited by sensing and not the control. A separate study with a single seed was trained to a $1$\,cm and $1^\circ$ gate. It was later evaluated at a $2$\,cm and $2^\circ$ gate over $300$ episodes. Its all-agents-docked success increased from $80\%$ to $99\%$ when the sensor uncertainty was removed. As the bias does not average out, the policy has no method of judging the true docking state. Below a $3$\,cm gate, improving the relative navigation is more effective than improving the policy.

It is also worth mentioning the limitations of the model. The control command is acceleration, and uncertainties in mass and inertia are captured by the small biases in the actuator uncertainty rather than a change in mass. The GEO orbital coupling is weak, and it should not be assumed that the results transfer to low Earth orbit (LEO). Finally, the attitude and translational actuation are decoupled, and the large angular $\Delta v$ suggests the angular fuel cost is poorly tuned.

\section{Conclusion}
\label{sec:conclusion}

This work extended multi-agent reinforcement learning docking to 6-DOF with a decentralised high-order control barrier function safety filter. MAPPO was used to train nine 6U CubeSat-sized agents operating in a GEO orbit with Clohessy--Wiltshire relative-orbit dynamics and quaternion attitude kinematics. Each agent's policy observed only its own state and the state of the two nearest agents through realistic distance-dependent relative navigation. A per-agent QP CBF was combined with the learned policy to enforce safety during training and during evaluation. The system achieved a $99.54\%$ complete success rate under sensing uncertainty at a $4$\,cm position and $2^\circ$ attitude capture gate with no collisions. Each agent used $0.345$\,m/s of $\Delta v$, $127\%$ more than a collision-agnostic LQR reference. This includes the cost of collision avoidance manoeuvres enabling the agents to remain inside a safe set. When the same reference LQR is evaluated with the safety filter, the fleet deadlocks. It avoids all inter-agent collisions but achieves no successes, demonstrating that the filter improves safety but not performance.

It was found that the filter was required for the training to occur at all with the baseline configuration. Therefore, the filter is not only required for safety, but it also makes learning easier by enforcing operation in the safe set. However, the policy trained with the filter became dependent on it and failed to avoid collisions when evaluated without the filter. The baseline policy was trained with the $m=8$ superellipsoid, but deployment with a half-space keep-out led to the most favourable results. This result suggests that the training and deployment filters need not be the same, and the selection is a design choice where the training filter can provide safe but fast exploration during training, and the deployment filter can ensure safety through a stricter filter.

The baseline policy trained with nine agents transferred without modification to swarms of up to 16 agents, with per-agent capture above $99\%$. However, contacts appeared from $N=12$, and as the number of agents increased, success dropped as the QP became infeasible due to congestion. This was not a failure of the policy to dock, and the swarm size was limited by the feasibility of the filter. Finally, the controller was estimated to be on-board feasible, requiring approximately $340$\,kFLOP per step, $690$\,kFLOP in the worst case, and $74$\,KiB of storage with int8 weights.

These results demonstrate that CBFs can be used with communication-constrained MARL during training and deployment to enforce safety while preserving performance. However, the actuator and sensing uncertainties considered are unbounded Gaussian. Therefore, the demonstrated safety is empirical and can only be certified probabilistically. 

In this setup, the final docking precision is limited by the modelled sensing to approximately a $3$\,cm gate and further improvements would require better relative navigation. Future work could explore the method with greater orbital coupling in LEO under greater uncertainties in mass and inertia. Another extension could be coupled attitude and translational actuation with stronger emphasis on angular fuel consumption. Port assignment that reduces long and unrealistic crossing paths coupled with staggered arrival and compressed inter-agent communication would enable the method to be extended to larger swarms. The combination of a decentralised learned policy with differing safety filters present in training and deployment lays the groundwork for future investigations in safe multi-spacecraft docking.

\acknowledgements
Claude was used to reformat the LaTeX source file of this paper and for coding assistance.

\bibliographystyle{IEEEtran}
\bibliography{refs}

\end{document}